\documentclass[journal]{IEEEtran}
\usepackage{amsmath,amsfonts}
\usepackage{algorithmic}
\usepackage{algorithm}
\usepackage{array}
\usepackage[caption=false,font=normalsize,labelfont=sf,textfont=sf]{subfig}
\usepackage{textcomp}
\usepackage{stfloats}
\usepackage{url}
\usepackage{verbatim}
\usepackage{graphicx}
\usepackage{cite}
\usepackage{multirow}
\usepackage{booktabs}
\usepackage{makecell}
\usepackage{adjustbox}
\usepackage[table]{xcolor}
\usepackage[colorlinks,linkcolor=blue,citecolor=blue]{hyperref}
\let\oldcite=\cite
\renewcommand{\cite}[1]{\textcolor{blue}{\oldcite{#1}}}

\begin{document}

\title{PowerVLA: A Progress-Guided and Execution-Aware Vision-Language-Action Framework for Power Distribution Operations}

\author{
  Guowei Wang,
  Congjia Su,
  Ran Zhao,
  Zhen Zhao,
  Xu Hao,
  Zhengping Che,
  Zheng Wang,
  Jingyi Xu,
  Shu Wang,
  Sian Li,
  Jingyang Sun,
  Guozheng Peng
\thanks{(Guowei Wang and Congjia Su contributed equally to this work.)}
\thanks{G. Wang, C. Su, R. Zhao, Z. Zhao, X. Hao, J. Xu, S. Wang, and S. Li are with the Beijing Innovation Center of Humanoid Robotics, Beijing 101111, China.}
\thanks{Z. Che (corresponding author, e-mail: z.che@x-humanoid.com) is with the Beijing Innovation Center of Humanoid Robotics, Beijing 101111, China.}
\thanks{Z. Wang (co-corresponding author, e-mail: wangzheng@hnu.edu.cn) is with the China Electric Power Research Institute, Beijing 100192, China.}
\thanks{G. Peng and J. Sun are with the China Electric Power Research Institute, Beijing 100192, China.}
}


\maketitle

\begin{abstract}
Live working and switching operations in power distribution networks require precise manipulation and reliable execution under strict grid safety codes and procedural constraints. Existing Vision-Language-Action (VLA) models lack explicit modeling of arm–hand coordination and task progress in complex electrical maintenance scenarios. Moreover, conventional imitation learning underutilizes historical trajectories of varying quality, while high-voltage safety risks limit further policy improvement through online reinforcement learning (RL). To address these limitations, this work proposes PowerVLA, an execution-aware dexterous VLA framework for autonomous power distribution operations. PowerVLA employs Dexterous VLA to achieve coordinated control of the robotic arm and dexterous hand, uses a progress execution expert together with an execution state machine to monitor critical operation steps, and further exploits progress signals for offline trajectory relabeling and value-based policy optimization. Experiments on real wheeled humanoid robot and bipedal humanoid robot show that PowerVLA achieves an average success rate of 90\% across typical distribution tasks (e.g., knob switching, plug insertion), long-horizon tasks, and tool-based inspection tasks, outperforming the strongest external baseline by 31 percentage points and the variant without offline RL by 12 percentage points. The results demonstrate that using task progress as a unified signal can effectively connect execution monitoring with offline policy optimization, thereby improving the operational reliability of intelligent inspection and maintenance robots in power distribution scenarios without requiring risky online RL interactions.
\end{abstract}


\section{Introduction}

\begin{figure}[htbp]
\centering
\includegraphics[width=0.48\textwidth]{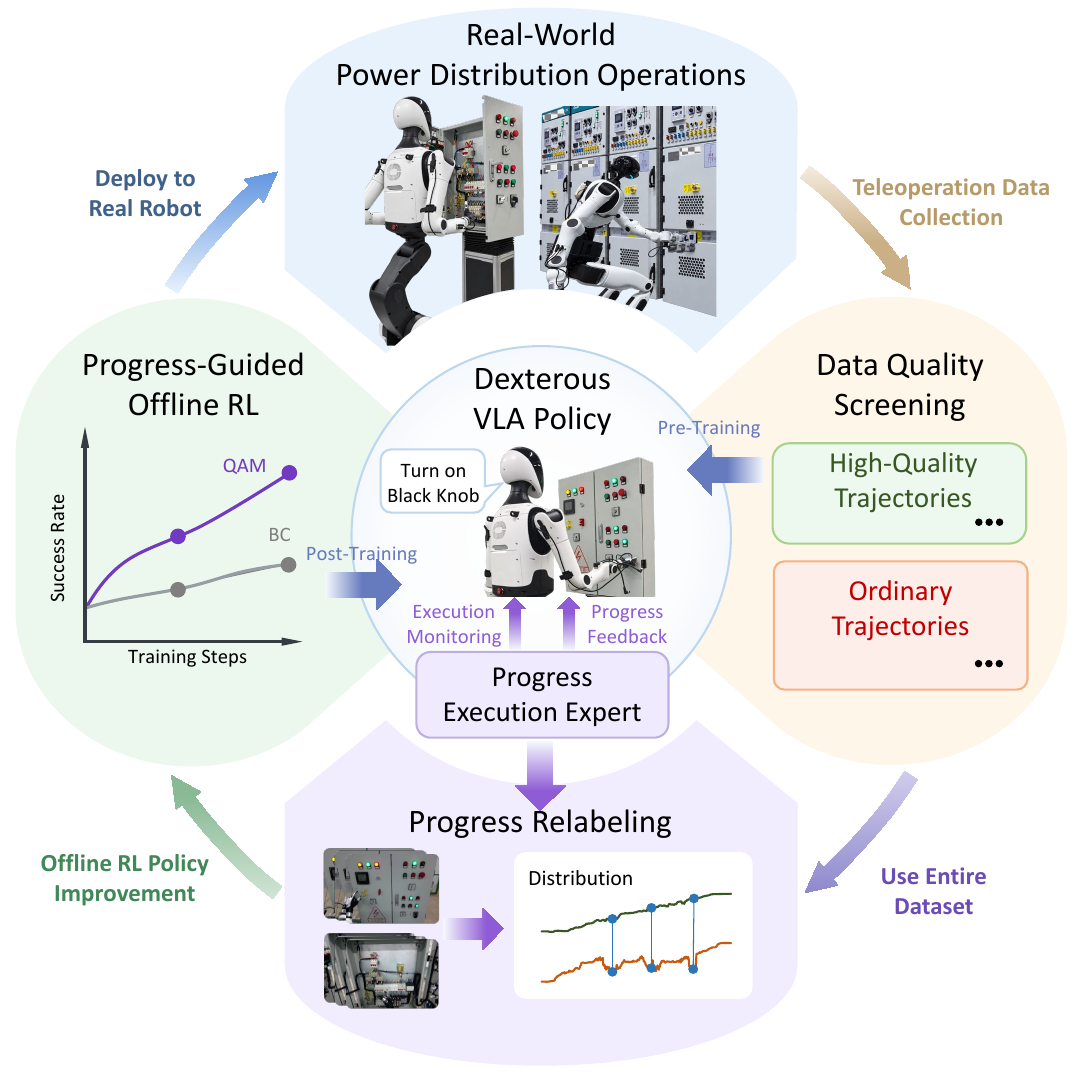}
\caption{Training and deployment pipeline of PowerVLA for real-world power distribution operations.}
\label{fig_1}
\end{figure}

\IEEEPARstart{W}{ith} the accelerating evolution of smart grids, power distribution scenarios require unprecedented levels of operational resilience and efficiency. Yet, the complex coupling of high-voltage hazards, confined operating spaces, and strict safety protocols poses significant barriers to traditional automation. Consequently, deploying robotic systems to substitute human labor in these hazardous, labor-intensive tasks has become an imperative for ensuring personnel safety and grid stability\cite{fan2023specific, 9666807}.

Existing research on robots for electric power applications has covered inspection, equipment condition monitoring, navigation and localization, and the operation of certain switches and buttons\cite{8859590, 10058881, 10058889, 10899798, 11777734}. However, most systems still rely on device-specific perception modules and predefined trajectories, requiring extensive engineering effort to tune the manipulation targets and task procedures\cite{guo2026infrared}. Although effective in structured environments, these approaches are limited to predefined skills and struggle with dexterous manipulation and diverse tool interactions in power distribution operations. Moreover, decoupled perception, planning, and control hinder arm–hand coordination, limiting autonomy and adaptability in long-horizon tasks\cite{li2025developments}.

In recent years, Vision-Language-Action (VLA) models have provided a new technical paradigm for developing general-purpose robotic policies with task generalization capabilities by jointly modeling visual observations, language instructions, and robot actions\cite{o2024open, kim2024openvla, intelligence2025pi, bjorck2025gr00t, fan2026xr1}. However, directly applying existing VLA models to real-world power distribution operations still faces several key challenges.

Existing VLA models are mainly trained on diverse general-purpose robotic datasets, with a strong focus on tabletop pick-and-place tasks using grippers\cite{black2024pi_0, bjorck2025gr00t}. VLA models specifically designed for industrial scenarios, such as power distribution operations, remain limited. Real-world power distribution tasks involve a wide range of fine contact-rich manipulations, including operating knobs, buttons, switches, cabinet doors, and tools. These tasks typically require coordinated control of robotic arms and dexterous hands under contact constraints, sustained force application, and motions at multiple scales\cite{Chen2023Intelligent}. The policy architectures of general-purpose VLA models are therefore not well suited to such high-precision manipulation requirements.

Current VLA methods primarily follow an observe–act paradigm\cite{kim2024openvla}, lacking explicit assessment of execution outcomes. However, long-horizon power distribution operations require strict adherence to standard operating procedures (SOP)\cite{9666807}, including reliable assessment of subtask completion and action effectiveness\cite{sliwowski2024conditionnet}. For instance, knob rotation may fail due to slippage, or a partially opened cabinet door may rebound due to loss of contact. Conventional VLA methods struggle to distinguish normal task progression from execution stagnation or regression\cite{zhi2025closed, gu2025safe}, allowing local errors to accumulate and ultimately cause task failure.

Power distribution operations demand precise manipulation and high execution reliability. However, VLA models rely heavily on imitation learning, making their performance sensitive to demonstration quality\cite{mehta2025stable, chi2025diffusion}. Behavior cloning on unfiltered demonstrations may introduce hesitant, redundant, and inefficient behaviors. Although reinforcement learning (RL) can improve policy performance, the safety risks of power distribution operations make online trial-and-error learning impractical\cite{8859593, baumann2024safe, 10838271, 10930731}. Moreover, offline datasets typically provide only sparse binary rewards, limiting effective policy optimization\cite{intelligence2025pi}.

To address the limitations of existing VLA models in high-precision dexterous manipulation and execution-state awareness, as well as the challenges of policy optimization under safety constraints and sparse offline rewards, this work proposes PowerVLA: a progress-guided and execution-aware VLA framework for power distribution operations (Fig. \ref{fig_1}). The proposed framework develops a Dexterous VLA policy for coordinated robotic arm–dexterous hand manipulation and uses task progress as a unified variable. During online execution, a progress execution expert perceives task progression and drives workflow transitions accordingly. During offline learning, the same progress model is used to perform progress relabeling on historical trajectories, while value learning and Q-learning with adjoint matching are incorporated to improve the base VLA policy\cite{li2026q}. In this way, PowerVLA improves the execution reliability and success rate of power distribution operations without requiring online RL interaction.

The main contributions of this work are summarized as follows:

\begin{itemize}
\item{We propose an execution-aware Dexterous VLA framework that integrates high-degree-of-freedom (DoF) arm–hand coordination with task progress monitoring, enabling fine-grained manipulation and reliable execution of long-horizon SOP tasks in power distribution operations.}
\item{We propose a progress-guided offline policy optimization method that integrates progress-based reward relabeling, distributional value learning, and Q-learning with adjoint matching to exploit offline trajectories of varying quality without online RL interactions.}
\item{We validate PowerVLA on two real-world robotic platforms covering low-voltage distribution operations and high-voltage switchgear inspection. Real-robot experiments show that PowerVLA achieves an average success rate of 90\% on power distribution operations, outperforming the best external baseline by 31 percentage points.}
\end{itemize} 

\section{Related work}

\subsection{Vision-Language-Action Models for Robot Manipulation}
Leveraging large-scale robotic datasets and pretrained vision-language models, VLA policies enable end-to-end action generation with generalization across tasks, environments, and robotic platforms\cite{o2024open, kim2024openvla, black2024pi_0, wu2025robomind}. Action chunking, diffusion policies, and flow matching further improve the modeling of long-horizon, high-dimensional continuous actions\cite{kim2025fine}. Recent studies have extended VLA to dexterous manipulation\cite{bjorck2025gr00t, zhong2026dexgraspvla}, leveraging human manipulation videos, motion retargeting, and cross-embodiment representations to improve data scalability\cite{zhang2026unidex}, while incorporating fine-grained 3D perception and tactile feedback to support contact-rich manipulation\cite{Liu_2026_CVPR}.

Despite these advances, existing studies primarily focus on general-purpose manipulation and cross-task generalization. Power distribution operations impose stricter requirements on arm--hand coordination due to densely arranged components, confined spaces, and precise contact interactions. To address these requirements, Dexterous VLA explicitly models arm--hand coordination, providing a foundation for execution monitoring and offline policy optimization.

\subsection{Task Progress Estimation and Execution Monitoring}
Execution-state awareness is essential for reliable long-horizon manipulation. Early studies focused on success and failure detection\cite{sliwowski2024conditionnet}, while subsequent methods incorporated execution-stage recognition, failure diagnosis, and recovery mechanisms\cite{li2026tcot}. However, their reliance on binary signals or discrete execution stages limits the characterization of continuous task progression. Recent studies have explicitly modeled task progress to facilitate subtask transitions\cite{liu2026palm}, guide action generation\cite{yan2026progressvla}, and enable offline policy optimization\cite{kim2026progvla}.

In contrast, PowerVLA uses continuous task progress as a unified signal for execution monitoring and offline policy optimization. It identifies normal progression, completion, stagnation, and regression to guide execution decisions, while relabeling offline trajectories to construct dense rewards for policy improvement.

\subsection{Reinforcement Learning for Vision-Language-Action Models}
RL has emerged as an important post-training approach for overcoming the limitations of imitation learning in VLA models. Existing methods employ policy-gradient optimization or online RL\cite{rss2025_conrftareinforce, li2026simplevla}, learn reward, value, and advantage functions \cite{xia2026robovaluerl}, or leverage autonomous execution data, failure trajectories, and human interventions for policy improvement\cite{intelligence2025pi, xu2025hacts, wang2026learning}. Human preferences and process-level feedback have also been introduced to alleviate reward sparsity \cite{fei2026srpo}. With the adoption of diffusion and flow matching in robotic policies, Diffusion-QL and Flow Q-Learning employ value functions to guide generative policies toward high-value actions\cite{wang2022diffusion}, while QAM further exploits action-value gradients for stable policy improvement\cite{li2026q}.

However, existing methods often rely on online exploration, simulation, human feedback, or reward-annotated offline data\cite{intelligence2025pi, wang2026learning}. Such requirements are difficult to satisfy in high-risk power distribution scenarios, where online exploration is impractical and historical trajectories typically lack dense rewards. PowerVLA addresses these limitations by using a progress execution expert trained on high-quality trajectories to relabel offline data. The resulting progress-based rewards support value learning and Q-guided flow policy optimization, improving manipulation capability and execution reliability without additional online interaction.

\section{Preliminaries and overview}
\subsection{Problem Formulation}
This study considers long-horizon dexterous robotic manipulation in real-world power distribution operations. Given a language instruction \(l\), the robot generates actions based on the current visual observation and proprioceptive state and completes multiple ordered subtasks according to a prescribed procedure. 

At time \(t\), the robot observation is denoted by \(o_t=(I_t,s_t)\), where \(I_t\) denotes the visual observation and \(s_t\) denotes the robot proprioceptive state. We further define the complete policy condition as \(x_t=(o_t,l)\). Given \(x_t\), the VLA policy generates an action chunk \(H\).

We represent a complete power distribution operation as an ordered sequence of subtasks. The robot proceeds to the next subtask only after the current subtask has been completed correctly. We model the above robot interaction process as a Markov decision process (MDP), \(\mathcal{M}=(\mathcal{X},\mathcal{A},\mathcal{P},r,\gamma)\), where \(\mathcal{X}\) denotes the robot decision-input space, \(\mathcal{A}\) denotes the action space, \(\mathcal{P}\) denotes the state-transition process, \(r\) denotes the reward function, and \(\gamma\in(0,1)\) is the discount factor.  Under policy \(\pi\), the discounted cumulative return from time \(t\) is defined as

\begin{equation}
G_t=\sum_{k=0}^{\infty}\gamma^k r_{t+k}
\end{equation}

The corresponding action-value function is defined as \(Q^{\pi}(x_t,A_t) = \mathbb{E}_{\pi,\mathcal{P}}\left[G_t \mid x_t,A_t\right]\), which represents the expected cumulative return obtained by executing action chunk \(A_t\) conditioned on \(x_t\) and subsequently following policy \(\pi\). The basic objective of policy learning is to maximize the expected cumulative return:
\begin{equation}
J(\pi)
=
\mathbb{E}_{\pi,\mathcal{P}}
\left[
\sum_{t=0}^{\infty}\gamma^t r_t
\right]
\end{equation}
Online RL requires the robot to actively explore and generate new successful and failed experiences, which is generally unacceptable in high-risk power-system environments. Therefore, this work aims to learn and improve the policy using existing robotic data without introducing online RL interactions, enabling the robot to perform long-horizon dexterous manipulation and improving its execution success rate in real-world power distribution tasks. The final objective is expressed as
\begin{equation}
SR(\pi_{\theta}) > SR(\pi_{\beta})
\end{equation}
where \(\pi_{\beta}\) denotes the base behavior policy learned from high-quality successful demonstrations, \(\pi_{\theta}\) denotes the policy further optimized using large-scale offline data, and \(SR\) denotes the execution success rate of a policy on the target power distribution tasks.

\begin{figure*}[htbp]
\centering
\includegraphics[width=0.9\textwidth]{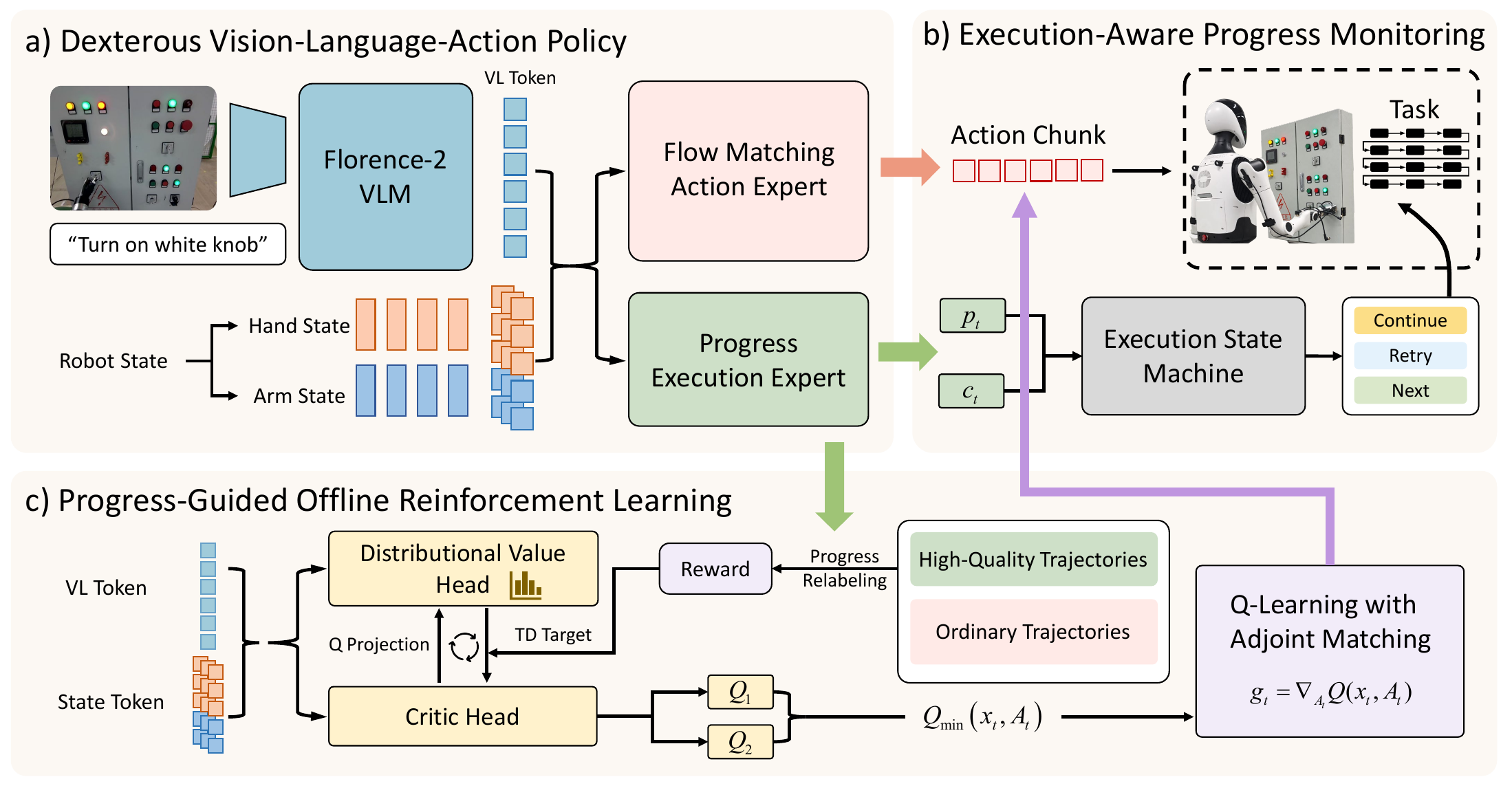}
\caption{Architecture of PowerVLA, consisting of Dexterous VLA, Execution-Aware Progress Monitoring, and Progress-Guided Offline RL.}
\label{fig_2}
\end{figure*}

\subsection{PowerVLA overview}
As shown in Fig. \ref{fig_2}, PowerVLA consists of three components: Dexterous VLA, Execution-Aware Progress Monitoring, and Progress-Guided Offline RL.

Dexterous VLA adopts a dual-system VLA architecture, in which the vision-language model (VLM) is is responsible for understanding task semantics and scene information, while Flow Matching models high-dimensional continuous action distributions for fine-grained manipulation\cite{lipman2023flow}. To account for the differences in motion spaces and control characteristics between robotic arms and dexterous hands, we employ separate state encoders and vision-language-conditioned bidirectional cross-attention to explicitly model arm–hand interdependencies, enabling coordinated action generation. Dexterous VLA is first trained on high-quality successful trajectories and subsequently serves as the reference policy for offline policy optimization.

The progress execution expert integrates the current visual-semantic information with the recent history of robot states to estimate subtask progress and completion status. Based on the estimated execution state, the execution state machine determines whether to continue execution, retry the current subtask, or switch to the next subtask.

The same progress execution expert is used in Progress-Guided Offline RL. It first learns progress evolution patterns from high-quality successful trajectories and then performs progress relabeling on the offline dataset. A reward function is constructed based on progress changes and completion information, and the corresponding action-value function is learned. Finally, the base Flow-Matching policy is optimized offline using Q-learning with adjoint matching.

\section{Methodology}
\subsection{Dexterous Vision-Language-Action Base Policy}
The Dexterous VLA model consists of a vision-language encoder and a Flow-Matching action expert. Power distribution operations require accurate recognition and localization of small, visually similar, and densely distributed components rather than open-ended language generation. Florence-2\cite{xiao2024florence} offers region-level visual grounding with a compact architecture, facilitating efficient domain adaptation with limited demonstrations and low-latency inference. We therefore adopt its vision tower and language encoder and retain token-level multimodal representations, enabling the action expert to selectively attend to target components and potential contact regions.

Power distribution operations require coordinated arm–hand manipulation, where the robotic arm provides large-range positioning and the dexterous hand performs fine-grained contact interactions, such as grasping handles, rotating knobs, and toggling switches. However, homogeneous joint representations may obscure subtle hand-state variations due to the larger motion ranges of the arm. To address this issue, we introduce a vision-language-conditioned arm--hand coordination encoder that preserves actuator-specific state information while modeling cross-actuator dependencies.

Given the observation $o_t=(I_t,s_t)$ at time $t$ and the language instruction $l$, we partition the proprioceptive state $s_t$ into the robotic arm state $s_t^{\mathrm{arm}}$ and the dexterous hand state $s_t^{\mathrm{hand}}$. The policy jointly predicts an action chunk of length $H$ at each inference step:

\begin{equation}
A_t = [A_t^{\mathrm{arm}}, A_t^{\mathrm{hand}}]
\sim \pi_\beta(\cdot \mid o_t,l), \qquad
A_t \in \mathbb{R}^{H \times d}
\end{equation}

Here, $d$ denotes the full action dimension, and $A_t^{\mathrm{arm}}$ and $A_t^{\mathrm{hand}}$ contain the arm and hand control targets, respectively, for the next $H$ time steps. Proprioceptive states and actions are normalized using their respective statistics to mitigate the influence of heterogeneous joint ranges.

We first employ two independent state encoders to project the arm and hand states into a common feature space:

\begin{equation}
e_t^{\mathrm{arm}} = g_{\mathrm{arm}}(s_t^{\mathrm{arm}}), \qquad
e_t^{\mathrm{hand}} = g_{\mathrm{hand}}(s_t^{\mathrm{hand}})
\end{equation}

Meanwhile, the vision-language encoder extracts token-level multimodal features $Z_t=f_{\mathrm{VLM}}(I_t,l)$. To incorporate task semantics and scene information into arm--hand coordination, we obtain a global condition $e_t^{\mathrm{vl}}$ through weighted pooling and linear projection of $Z_t$.

We employ two Transformer branches with bidirectional cross-attention to model arm--hand interdependencies. Each branch incorporates the state features of the complementary actuator conditioned on $e_t^{\mathrm{vl}}$. The resulting interaction features are fused with the original state embeddings through residual connections:

\begin{equation}
\begin{aligned}
\tilde{e}_t^{\mathrm{arm}} &=
e_t^{\mathrm{arm}}+
\mathcal{T}_{\mathrm{arm}}(e_t^{\mathrm{arm}},
e_t^{\mathrm{hand}}+e_t^{\mathrm{vl}}),\\
\tilde{e}_t^{\mathrm{hand}} &=
e_t^{\mathrm{hand}}+
\mathcal{T}_{\mathrm{hand}}(e_t^{\mathrm{hand}},
e_t^{\mathrm{arm}}+e_t^{\mathrm{vl}})
\end{aligned}
\end{equation}

Here, $\mathcal{T}_{\mathrm{arm}}$ and $\mathcal{T}_{\mathrm{hand}}$ denote the two cross-attention-based Transformer branches. To encourage cross-actuator information retention, we introduce an auxiliary cross-reconstruction objective:

\begin{equation}
\begin{aligned}
\mathcal{L}_{\mathrm{rec}} ={}&
\left\|D_{\mathrm{arm}}(h_t^{\mathrm{hand}})
-s_t^{\mathrm{arm}}\right\|_2^2\\
&+\left\|D_{\mathrm{hand}}(h_t^{\mathrm{arm}})
-s_t^{\mathrm{hand}}\right\|_2^2
\end{aligned}
\end{equation}

where $h_t^{\mathrm{arm}}$ and $h_t^{\mathrm{hand}}$ denote the Transformer outputs before residual fusion, and $D_{\mathrm{arm}}$ and $D_{\mathrm{hand}}$ are the corresponding reconstruction decoders.

The coordination-enhanced representations $\tilde{e}_t^{\mathrm{arm}}$ and $\tilde{e}_t^{\mathrm{hand}}$, together with $Z_t$, condition the Flow-Matching action expert. The action expert jointly models arm and hand actions within a unified velocity field, enabling coordinated behaviors such as finger closure after target alignment and continued arm motion under stable hand contact.

During base-policy training, we first perform behavior learning using the high-quality successful trajectories $\mathcal{D}_{\mathrm{HQ}}$. This dataset consists of trajectories that are complete, exhibit stable actions, and satisfy the task termination conditions. For an action chunk $A_t$ extracted from a demonstration trajectory, we sample Gaussian noise of the same dimension, $\epsilon\sim\mathcal{N}(0,I)$, and a flow time $\tau\sim\mathcal{U}(0,1)$. We then construct a linear probability path between the expert action and Gaussian noise: \(A_t^{\tau}=(1-\tau)\epsilon+\tau A_t\). The corresponding target velocity field is

\begin{equation}
u_t^{\tau}
=
\frac{\partial A_t^{\tau}}{\partial \tau}
=
A_t-\epsilon
\end{equation}

The action expert $v_\beta$ predicts the conditional velocity field based on the vision-language condition, proprioceptive states, and the current noisy action chunk:

\begin{equation}
\hat{u}_t^{\tau}
=
v_\beta
\left(
A_t^{\tau},
\tau
\mid
Z_t,
\tilde{e}_t^{\mathrm{arm}},
\tilde{e}_t^{\mathrm{hand}}
\right)
\end{equation}

Accordingly, the base policy is trained using the following Flow-Matching objective:

\begin{equation}
\mathcal{L}_{\mathrm{FM}}(\beta)
=
\mathbb{E}_{\substack{{D}_{\mathrm{HQ}},\epsilon,\tau}}
\left[
\left\|
\hat{u}_t^\tau-u_t^\tau
\right\|_F^2
\right]
\end{equation}

Sampling multiple noise instances for the same demonstration action chunk expands the supervision of the velocity field without requiring additional robot trajectories.

During inference, the vision-language condition and proprioceptive states are encoded only once. Starting from a randomly sampled noisy action chunk, the action expert follows the learned velocity field toward the final action sequence. The policy trained on $\mathcal{D}_{\mathrm{HQ}}$ is denoted by $\pi_\beta$. This policy serves, on the one hand, as the base policy of Dexterous VLA, providing stable initial behavior for different power distribution operations, and, on the other hand, as the reference policy for the subsequent Progress-Guided Offline RL stage.

\subsection{Execution-Aware Progress Monitoring}
Standard VLA policies typically follow an ``observation--action'' paradigm, in which an action chunk is generated directly from the current observation without explicitly evaluating the effect of action execution. Consequently, they are difficult to apply to long-horizon SOP tasks in power distribution operations. To improve the online awareness of execution outcomes in PowerVLA, we propose Execution-Aware Progress Monitoring, which uses continuous task progress as the core signal to provide a unified representation of normal progression, completion, stagnation, and regression, and accordingly adjusts the subsequent execution process.

For each subtask, the system maintains an execution context consisting of vision-language features and a short-term history of proprioceptive states. Let \(S_t=[s_{t-L+1},\ldots,s_t]\) denote a robot proprioceptive state sequence of length $L$ that includes the current state. We introduce a lightweight progress execution expert $E_\beta$ that reuses the token-level vision-language features $Z_t$ produced by the vision-language encoder. The sequence $S_t$ is temporally encoded to form a state query that captures recent motion changes. This query aggregates visual evidence relevant to the current execution stage from $Z_t$ and is then fused with the global vision-language features. Two prediction heads subsequently output the continuous progress and completion probability:
\begin{equation}
(p_t,c_t)=E_\beta(Z_t,S_t),\qquad
p_t,c_t\in[0,1]
\end{equation}
Here, the progress prediction $p_t$ represents the relative execution progress of the current subtask from its start to completion, while the binary completion prediction $c_t$ represents the probability that the current state satisfies the subtask completion condition. The short-term state sequence provides the model with information about the direction and magnitude of joint changes. The two outputs, $p_t$ and $c_t$, are complementary: $p_t$ characterizes the continuous evolution of the execution process, whereas $c_t$ determines whether the target state has been reached. Compared with relying only on a final success or failure decision, continuous progress provides trend information before an obvious failure occurs, allowing earlier detection of abnormal states in which actions are still being executed but the task is no longer progressing.

The progress execution expert is trained in a supervised manner using high-quality successful trajectories $\mathcal{D}_{\mathrm{HQ}}$. We use normalized time as the progress label, supervise the completion probability only over intervals with clearly defined completion states, and introduce an intra-trajectory ranking constraint so that the predicted progress is consistent with the actual execution order:
\begin{equation}
\mathcal{L}_{\mathrm{PE}}
=\lambda_p\mathcal{L}_{\mathrm{prog}}
+\lambda_r\mathcal{L}_{\mathrm{rank}}
+\lambda_c\mathcal{L}_{\mathrm{comp}}
\end{equation}
Here, $\mathcal{L}_{\mathrm{prog}}$ is a smooth progress regression loss, $\mathcal{L}_{\mathrm{rank}}$ preserves the progress ordering within each trajectory, and $\mathcal{L}_{\mathrm{comp}}$ is a completion classification loss with a valid-label mask. During training, gradients from this module to the VLM backbone are blocked.

To suppress single-frame prediction noise, the system applies exponential smoothing to the progress estimate $p_t$ and computes the progress increment within a window of length $L_p$ as $\Delta p_t=\bar{p}_t-\bar{p}_{t-L_p+1}$. A positive increment indicates continued task progression. An increment that remains too small within the window is identified as stagnation, whereas a sustained negative change beyond a threshold is identified as regression. A completion candidate is generated when both $p_t$ and the completion probability $c_t$ exceed their respective thresholds. To reduce false detections caused by occlusion, reflections, and camera disturbances, each event is confirmed only after its condition is satisfied for multiple consecutive control cycles. Regression is assigned a higher processing priority than stagnation.

Temporal information is modeled at two levels. Within the module, the short-term state history $S_t$ is used to estimate instantaneous progress, whereas outside the module, a progress window is used to determine long-term trends. 

We introduce an execution state machine to convert trend predictions into discrete control commands. During normal progression, the state machine returns continue; stagnation triggers retry. After a completion candidate is validated over consecutive control cycles, the system switches to the next subtask; at the terminal node, task execution is terminated. When switching subtasks, any pending actions from the previous subtask are discarded. In this way, the action policy is responsible for generating executable behaviors, the progress execution expert evaluates whether these behaviors produce the expected effects, and the execution state machine determines whether to continue, retry or switch to the next subtask.

In addition, $p_t$ and $c_t$ serve as unified signals for both online execution monitoring and offline policy optimization. In Progress-Guided Offline RL, the frozen progress execution expert generates progress labels for data of different quality levels, which are then used to construct dense rewards.

\subsection{Progress-Guided Offline Reinforcement Learning}
Although high-quality trajectories \(\mathcal{D}_{HQ}\) provide a reliable basis for behavior learning, they account for only a limited portion of the collected offline data. The remaining normal trajectories, including those collected through human-in-the-loop (HIL) execution, contain useful task-progress and corrective information but vary in execution quality. Directly applying behavior cloning to these trajectories may introduce hesitant, redundant, or ineffective behaviors into the learned policy. Meanwhile, human interventions provide explicit feedback on unsuccessful policy behaviors.

To address this issue, we propose Progress-Guided Offline RL. The method uses $\mathcal{D}_{\mathrm{HQ}}$ to establish a base policy and a progress evaluation criterion, and then constructs dense rewards using progress estimates, completion predictions, and human intervention signals. Value learning is subsequently used to distinguish behaviors of different quality and improve the policy without additional online RL interactions.

We freeze the progress execution expert trained on the high-quality trajectories and apply it to the entire offline dataset $\mathcal{D}_{\mathrm{all}}=\mathcal{D}_{\mathrm{HQ}}\cup\mathcal{D}_{\mathrm{O}}$. Here, $\mathcal{D}_{\mathrm{O}}$ denotes normal trajectories that are not included in the high-quality subset, including human-corrected trajectories collected through HIL execution. These trajectories vary in action smoothness, contact stability, and completion efficiency. During HIL execution, a human operator intervenes when the policy fails to execute the task effectively, and the takeover boundaries are recorded.

At each time step, the progress execution expert predicts the progress \(p_t\) and completion probability \(c_t\), allowing trajectories of different quality to be evaluated on a common scale. Effective actions correspond to increasing progress, whereas hesitant or inefficient actions produce only small progress changes. Short-term corrective actions may instead exhibit an initial decrease followed by recovery.

After relabeling, trajectories are organized into transitions \((x_t,A_t,r_t^H,x_{t+H},d_t)\) according to the action-chunk length \(H\), where \(d_t\) denotes the terminal indicator. The dense reward for an action chunk is defined as

\begin{equation}
r_t^H=w_p(p_{t+H}-p_t)+w_c(1-m_t)c_{t+H}-w_I\delta_t
\end{equation}

where \(w_p\), \(w_c\), and \(w_I\) weight the progress reward, completion reward, and intervention penalty, respectively. Here, \(\delta_t\in\{0,1\}\) indicates whether the action chunk reaches the onset of a human takeover, and \(m_t\in\{0,1\}\) indicates whether \(x_t\) belongs to a policy-executed segment that is subsequently corrected by a human intervention.

The progress term rewards effective progression and penalizes regression, while the completion term encourages subtask completion. The intervention penalty explicitly penalizes policy behaviors requiring human correction. For action chunks reaching a takeover boundary, the transition is truncated at the last policy-executed frame before the takeover and treated as terminal (\(d_t=1\)). Moreover, the completion reward is masked for policy-executed segments requiring subsequent human correction (\(m_t=1\)), preventing the policy from receiving completion rewards for human-assisted outcomes.

On the relabeled offline dataset, we learn twin action-value functions $Q_i(x_t,A_t)$,
$i\in\{1,2\}$, and a distributional state-value network $V_\eta(x_t)$. The Q networks estimate the expected return of each action chunk, while the V network models the distribution of action values in the offline dataset.

The V network is supervised by the conservative estimate of the target Q networks:
\begin{equation}
\hat{Q}_t =
\min_{i\in\{1,2\}}
{Q}_i(x_t,A_t)
\end{equation}
\begin{equation}
\mathcal{L}_V =
\mathbb{E}_{\mathcal{D}_{\mathrm{all}}}
\left[
\mathrm{CE}\left(
\Pi_{\mathcal{Z}}(\hat{Q}_t),
p_\eta(\cdot\mid x_t)
\right)
\right]
\end{equation}
where $p_\eta$ is the predicted discrete value distribution, and $\Pi_{\mathcal{Z}}$ projects the scalar Q estimate onto a fixed value support $\mathcal{Z}$. The scalar state value $V_\eta^{(q)}(x_t)$ is obtained as the $q$-quantile of this distribution. 

The resulting state value is then used to construct the Bellman target:
\begin{equation}
y_t =
r_t^H+\gamma^H(1-d_t)
V_\eta^q(x_{t+H})
\end{equation}

The two Q networks are independently optimized using
\begin{equation}
\mathcal{L}_Q =
\mathbb{E}_{\mathcal{D}_{\mathrm{all}}}
\left[
\sum_{i=1}^{2}
\left(
Q_i(x_t,A_t)-y_t
\right)^2
\right]
\end{equation}

The Q and V networks are updated alternately, while the target Q networks are updated through exponential moving averages to stabilize value learning.

After value learning, we optimize the action expert using Q-learning with Adjoint Matching (QAM)\cite{li2026q}. The policy to be optimized is initialized from the base policy $\pi_\beta$. QAM propagates the negative action-value gradient backward along the reference flow trajectory to obtain the adjoint gradient ${g}_t^\tau$. The QAM objective is defined as
\begin{equation}
\mathcal{L}_{\mathrm{QAM}}(\theta) =
\mathbb{E}\left[
\left\|
\frac{2(v_\theta-v_\beta)}{\sigma_\tau}
+\sigma_\tau{g}_t^\tau
\right\|_F^2
\right]
\end{equation}
where $\sigma_\tau=\sqrt{2\tau(1-\tau)}$, and $v_\beta$ and $v_\theta$ denote the reference and optimized velocity fields, respectively. The final policy objective is
\begin{equation}
\mathcal{L}_{\mathrm{actor}}(\theta) =
\lambda_{\mathrm{FM}}\mathcal{L}_{\mathrm{FM}}(\theta)
+\lambda_{\mathrm{QAM}}\mathcal{L}_{\mathrm{QAM}}(\theta)
\end{equation}

This objective improves action values while preserving the behavioral prior learned from high-quality demonstrations.

The final policy is denoted by $\pi_{\theta}$. The entire procedure uses only the offline dataset. Its objective is to fully exploit effective progress and corrective information contained in ordinary trajectories while preserving the high-quality action prior, such that $\pi_{\theta}$ achieves a higher task success rate than the reference policy $\pi_\beta$ without requiring online RL in safety-critical power distribution environments.

\begin{figure}[t]
\centering
\includegraphics[width=0.48\textwidth]{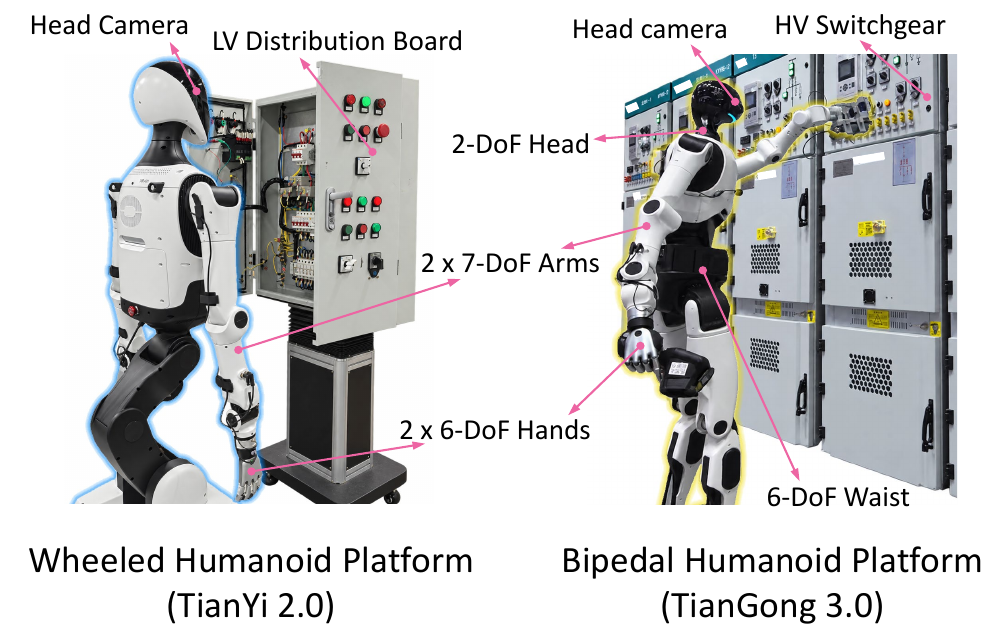}
\caption{Robotic platforms and power distribution operation environments.}
\label{fig_3}
\end{figure}

\begin{figure*}[!b]
\centering
\includegraphics[width=0.95\textwidth]{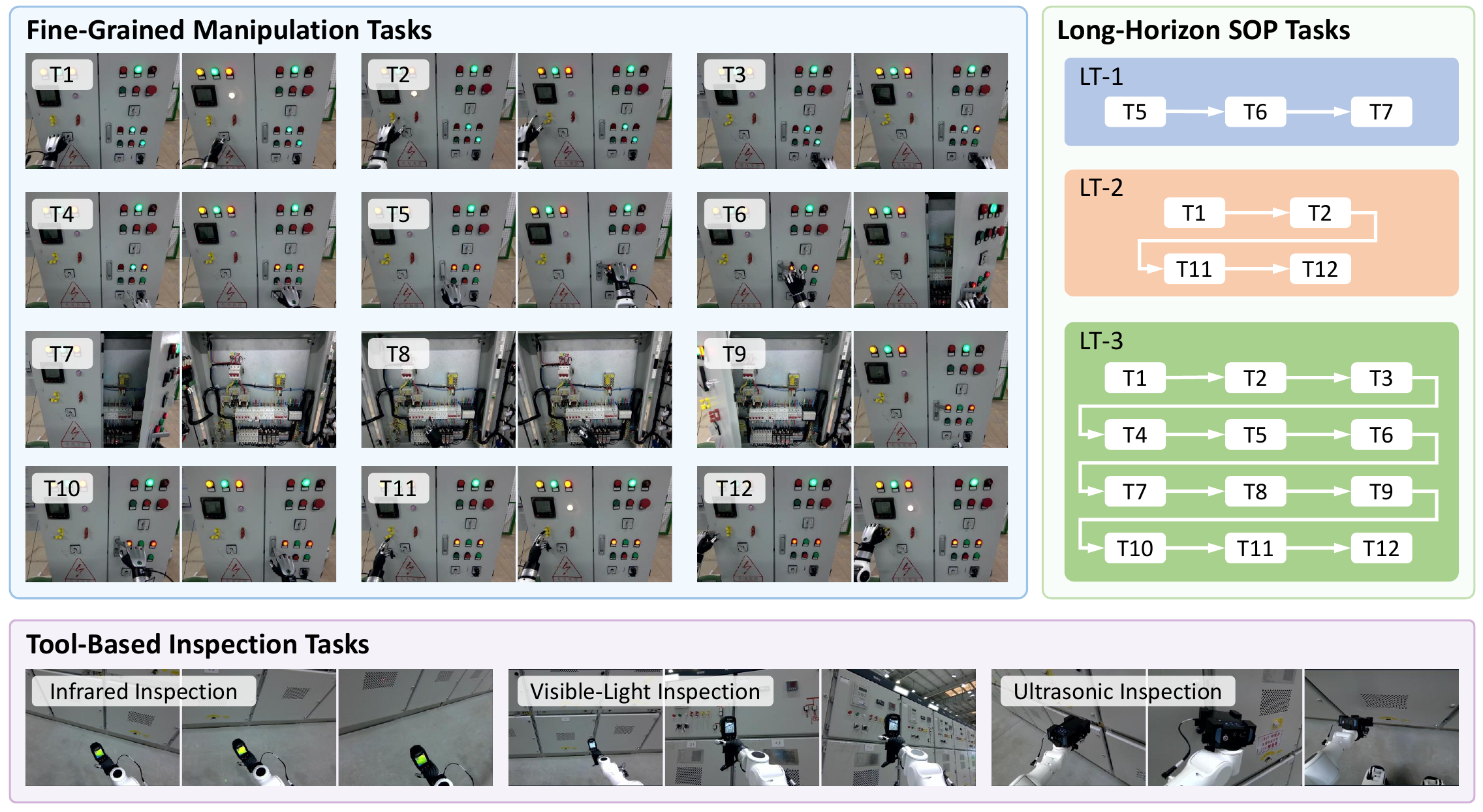}
\caption{Overview of real-world power distribution operation tasks, including 12 fine-grained manipulation tasks, 3 long-horizon SOP tasks, and 3 tool-based inspection tasks.}
\label{fig_4}
\end{figure*}

\section{Experiments}
\subsection{Experimental Setup}
\subsubsection{Hardware Setup}
To systematically evaluate the operational capability of PowerVLA in real-world power distribution scenarios, we constructed two experimental platforms with different robot embodiments and task characteristics, as shown in Fig. \ref{fig_3}. The two platforms respectively cover fine-grained manipulation tasks in low-voltage (LV) distribution boxes and tool-based inspection tasks in high-voltage (HV) switchgear.

The first platform employs the TianYi 2.0 wheeled humanoid robot\cite{tianyi2}, equipped with dual 7-DoF robotic arms and BrainCo V2 6-DoF hands\cite{brainco_revo2}. The second platform employs the TianGong 3.0 bipedal humanoid robot\cite{tienkung3}, which uses the same arm and hand configuration and additionally incorporates a 6-DoF waist and a 2-DoF head mechanism. Both platforms use only the head-mounted camera for visual observations. Robot visual observations, proprioceptive states, and action data are collected at 30 Hz, and control commands are executed at 30 Hz. 

\subsubsection{Experimental Design}
As shown in Fig. \ref{fig_4}, we design 12 fine-grained manipulation tasks for low-voltage distribution boxes. These tasks cover typical contact-rich operations, including rotation, pressing, grasping, pulling, opening or closing, and tightening, and require varying degrees of coordination between the robotic arms and dexterous hands. In addition to individual tasks, we construct three long-horizon tasks by sequencing multiple subtasks according to practical power distribution operating procedures. LT-1 consists of three subtasks (T5–T7), LT-2 comprises four subtasks (T1, T2, T11, and T12), and LT-3 integrates all 12 manipulation tasks into a complete sequential procedure. Each task requires the robot to execute all subtasks in the prescribed order.

On the bipedal humanoid robot platform, we design three tool-based inspection tasks for high-voltage switchgear, including three tasks: infrared inspection, visible-light inspection, and ultrasonic inspection. During execution, the robot must identify the target inspection region and adjust the tool to a spatial position and orientation that satisfy the measurement requirements. These tasks are mainly used to evaluate the applicability of PowerVLA across different robot morphologies and different types of power operations.

For each real-robot task, we collect 300 trajectories, including 200 high-quality successful trajectories and 100 ordinary trajectories, and train the model on NVIDIA A100 GPUs. We compare PowerVLA with six representative robotic manipulation policies: OpenVLA\cite{kim2024openvla} with autoregressive action generation, $\pi_0$\cite{black2024pi_0} with flow-matching action generation, SmolVLA\cite{shukor2025smolvla} with a lightweight VLA architecture, $\pi_{0.5}$\cite{pmlr-v305-black25a} with heterogeneous data co-training, GR00T N1.7\cite{bjorck2025gr00t} with a dual-system architecture, and Fast-WAM\cite{yuan2026fast} with joint video-action modeling. All baselines are reproduced following their original papers and publicly available implementations, using the recommended model configurations and training hyperparameters. During evaluation, each task is independently executed 20 times, and the task success rate is defined as the proportion of successful executions among all trials. For long-horizon tasks, a trial is considered successful only when all subtasks are completed in the predefined order and the final target state is reached.

\subsection{Evaluation of PowerVLA}
Table~\ref{tab_1} presents the task success rates of all methods on the two real-robot platforms. PowerVLA achieves the best performance across fine-grained manipulation tasks, long-horizon SOP tasks, and tool-based inspection tasks, with an average success rate of 90\%. This represents improvements of 12 and 31 percentage points over PowerVLA w/o Offline RL and the best external baseline, Fast-WAM, respectively. These results demonstrate its higher execution reliability in fine-grained manipulation and long-horizon tasks.

\begin{table*}[htbp]
\caption{Comparison of Success Rates on Real-World Power Distribution Tasks}
\label{tab_1}
\centering
\small
\renewcommand{\arraystretch}{0.95}
\setlength{\tabcolsep}{3pt}

\begin{adjustbox}{max width=\textwidth}
\begin{tabular}{l *{8}{c}}
\toprule
\textbf{Task}
& \makecell[c]{OpenVLA\\\cite{kim2024openvla}}
& \makecell[c]{$\pi_0$\\\cite{black2024pi_0}}
& \makecell[c]{SmolVLA\\\cite{shukor2025smolvla}}
& \makecell[c]{$\pi_{0.5}$\\\cite{pmlr-v305-black25a}}
& \makecell[c]{GR00T N1.7\\\cite{bjorck2025gr00t}}
& \makecell[c]{Fast-WAM\\\cite{yuan2026fast}}
& \makecell[c]{\textbf{PowerVLA}\\\textbf{(w/o RL)}}
& \textbf{PowerVLA} \\
\midrule

\multicolumn{9}{l}{%
\textit{Fine-grained manipulation tasks}} \\
\addlinespace[1pt]

T1: Turn on white knob
& 0.25 & 0.60 & 0.40 & 0.55
& 0.65 & 0.70 & 0.75 & \textbf{0.95} \\

T2: Open yellow connector
& 0.50 & 0.80 & 0.65 & 0.85
& 0.80 & 0.75 & 0.80 & \textbf{1.00} \\

T3: Turn on black knob
& 0.00 & 0.00 & 0.10 & 0.15
& 0.20 & 0.25 & 0.25 & \textbf{0.55} \\

T4: Turn on green button
& 0.65 & 0.95 & 0.80 & \textbf{1.00}
& \textbf{1.00} & 0.90 & 0.90 & \textbf{1.00} \\

T5: Release cabinet handle
& 0.30 & 0.45 & 0.35 & 0.65
& 0.60 & 0.70 & 0.75 & \textbf{0.90} \\

T6: Pull cabinet door
& 0.60 & 0.65 & 0.70 & 0.75
& 0.70 & 0.75 & 0.75 & \textbf{0.95} \\

T7: Open cabinet door
& 0.75 & \textbf{1.00} & 0.90 & \textbf{1.00}
& \textbf{1.00} & \textbf{1.00}
& \textbf{1.00} & \textbf{1.00} \\

T8: Turn on red switch
& 0.00 & 0.10 & 0.00 & 0.15
& 0.10 & 0.05 & 0.30 & \textbf{0.75} \\

T9: Close cabinet door
& 0.85 & \textbf{1.00} & \textbf{1.00} & 0.95
& \textbf{1.00} & \textbf{1.00}
& \textbf{1.00} & \textbf{1.00} \\

T10: Close cabinet handle
& 0.25 & 0.45 & 0.35 & 0.65
& 0.50 & 0.75 & 0.70 & \textbf{0.80} \\

T11: Close yellow connector
& 0.30 & 0.55 & 0.25 & 0.45
& 0.35 & 0.45 & 0.50 & \textbf{0.70} \\

T12: Tighten yellow nut
& 0.25 & 0.80 & 0.55 & 0.80
& 0.85 & 0.70 & 0.90 & \textbf{1.00} \\

\rowcolor{black!6}
\textbf{Average}
& 0.39 & 0.61 & 0.50 & 0.66
& 0.65 & 0.67 & 0.72 & \textbf{0.88} \\

\addlinespace[2pt]
\midrule

\multicolumn{9}{l}{%
\textit{Long-horizon SOP tasks}} \\
\addlinespace[1pt]

LT-1
& -- & -- & --
& 0.35 & 0.35 & 0.40 & 0.75 & \textbf{0.95} \\

LT-2
& -- & -- & --
& 0.10 & 0.10 & 0.15 & 0.80 & \textbf{0.90} \\

LT-3
& -- & -- & --
& 0.00 & 0.00 & 0.00 & 0.45 & \textbf{0.70} \\

\rowcolor{black!6}
\textbf{Average}
& -- & -- & --
& 0.15 & 0.15 & 0.18 & 0.67 & \textbf{0.85} \\

\addlinespace[2pt]
\midrule

\multicolumn{9}{l}{%
\textit{Tool-based inspection tasks}} \\
\addlinespace[1pt]

Infrared inspection
& -- & -- & --
& \textbf{1.00} & \textbf{1.00} & \textbf{1.00}
& \textbf{1.00} & \textbf{1.00} \\

Visible-light inspection
& -- & -- & --
& 0.70 & 0.75 & 0.80 & 0.85 & \textbf{0.95} \\

Ultrasonic inspection
& -- & -- & --
& \textbf{1.00} & \textbf{1.00} & \textbf{1.00}
& \textbf{1.00} & \textbf{1.00} \\

\rowcolor{black!6}
\textbf{Average}
& -- & -- & --
& 0.90 & 0.92 & 0.93 & 0.95 & \textbf{0.98} \\

\addlinespace[2pt]
\midrule

\rowcolor{black!10}
\textbf{Overall average}
& -- & -- & --
& 0.57 & 0.57 & 0.59 & 0.78 & \textbf{0.90} \\

\bottomrule
\end{tabular}
\end{adjustbox}
\end{table*}

For fine-grained manipulation tasks on the wheeled humanoid robot, PowerVLA w/o Offline RL still achieves a high average success rate without introducing Offline RL. This advantage is particularly evident in tasks involving high-precision contact and low error tolerance, indicating that the explicit modeling of arm--hand coordination in PowerVLA effectively improves execution stability for contact-intensive manipulation. After further incorporating Progress-Guided Offline RL, the average success rate increases from 72\% to 88\%. In particular, the success rates for \emph{Turn on red switch} and \emph{Turn on black knob} reach 75\% and 55\%, respectively. These results show that offline value learning using progress information from the offline dataset can further improve the execution success rate of fine-grained manipulation subtasks.

For long-horizon SOP tasks, PowerVLA achieves success rates of 95\%, 90\%, and 70\% on LT-1, LT-2, and LT-3, respectively, resulting in an average success rate of 85\%. In comparison, PowerVLA w/o Offline RL achieves an average success rate of 67\%, whereas the external baselines achieve only 15\%--18\%. This gap indicates that explicitly introducing the progress execution expert and execution state machine can effectively suppress the accumulation of local execution errors over long-horizon tasks, thereby improving the overall execution reliability of complex procedures.

For tool-based inspection tasks on the bipedal humanoid robot, PowerVLA achieves an average success rate of 98\%, further demonstrating its applicability beyond direct equipment manipulation to tool-based inspection in power distribution scenarios.

These results validate the unified design of PowerVLA, in which the progress execution expert supports both online execution monitoring and offline reward generation through progress relabeling. This mechanism improves fine-grained manipulation and long-horizon execution reliability without requiring online RL interactions.

\subsection{Ablation Study}
To further analyze the effects of key PowerVLA design components on robotic execution performance, this section presents ablation studies on Execution-Aware Progress Monitoring and Progress-Guided Offline Policy Improvement, respectively.

\textit{1) Can Progress Monitoring Improve Execution Assessment and Recovery?} 

\begin{figure}[htbp]
\centering
\includegraphics[width=0.48\textwidth]{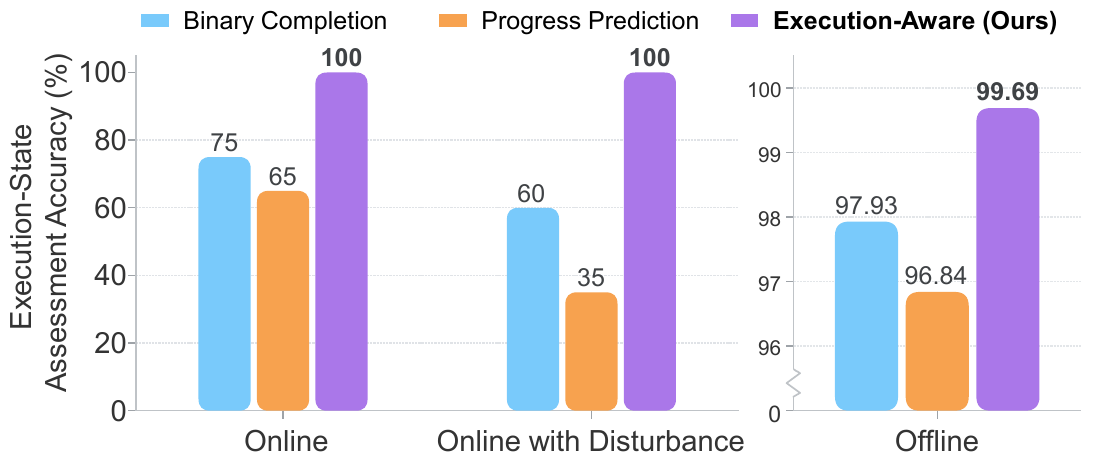}
\caption{Execution-state assessment accuracy under different evaluation conditions.}
\label{fig_5}
\end{figure}

We compare binary completion, progress prediction, and the full execution-aware mechanism. In the offline evaluation, state-assessment accuracy is measured on the offline datasets of each task. In the online evaluation, the LT-3 long-horizon task is executed 20 times, and the accuracy of subtask-state assessment and procedure-transition decisions is recorded. Disturbances are further introduced to evaluate robustness. The results are shown in Fig. \ref{fig_5}.

The full Execution-Aware mechanism achieves the highest task-state assessment accuracy in the offline, online, and perturbed online evaluations. The differences among the three methods are relatively small on offline data. However, under real long-horizon execution, the accuracy of Binary Completion and Progress Prediction drops to 75\% and 65\%, respectively, whereas the full method achieves 100\%. After Disturbances are introduced, this gap becomes even larger: the accuracies of the first two methods further decrease to 60\% and 35\%, respectively, while Full Execution-Aware still maintains 100\%.

These results indicate that simply making a binary judgment on whether a task is completed or estimating the current progress is insufficient to reliably support procedure transitions in long-horizon SOP. Binary completion typically focuses more on visual image features and cannot distinguish among normal execution, stagnation, and regression, whereas progress estimation generally focuses more on the robot's action state. In contrast, the full Execution-Aware mechanism combines continuous progress, completion probability, and temporal trends to identify execution states, enabling more reliable subtask transitions and timely error recovery in long-horizon tasks.

\begin{figure*}[htbp]
\centering
\includegraphics[width=0.95\textwidth]{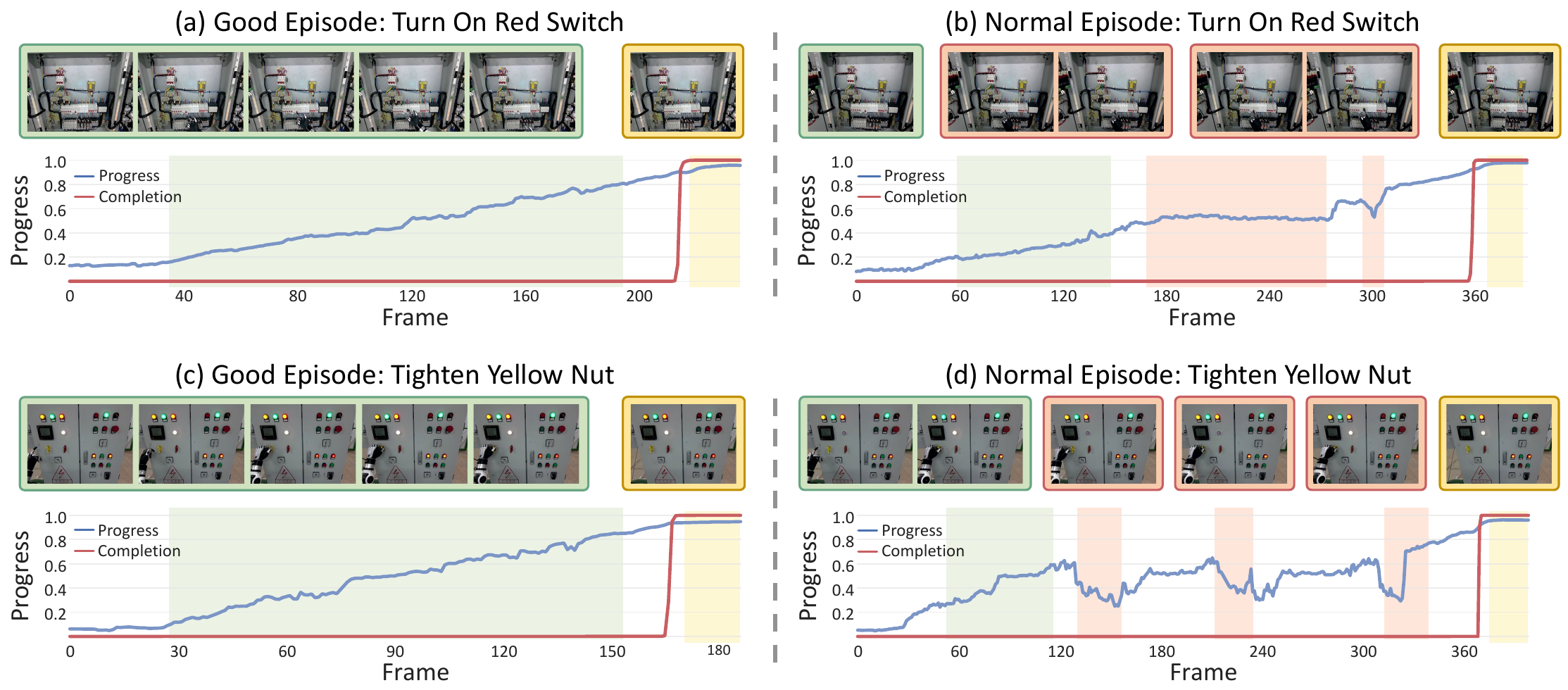}
\caption{Progress relabeling results for high-quality and ordinary episodes across two dexterous manipulation tasks.}
\label{fig_6}
\end{figure*}

Furthermore, Fig. \ref{fig_6} shows the progress relabeling results produced by the progress execution expert on representative trajectories from the offline dataset. For high-quality successful trajectories, the predicted progress increases smoothly as the task proceeds and approaches 1 near the terminal state, while the completion probability rises sharply only when the task is close to completion. This indicates that the model can effectively characterize continuous task progression during normal execution.

\begin{figure*}[htbp]
\centering
\includegraphics[width=0.90\textwidth]{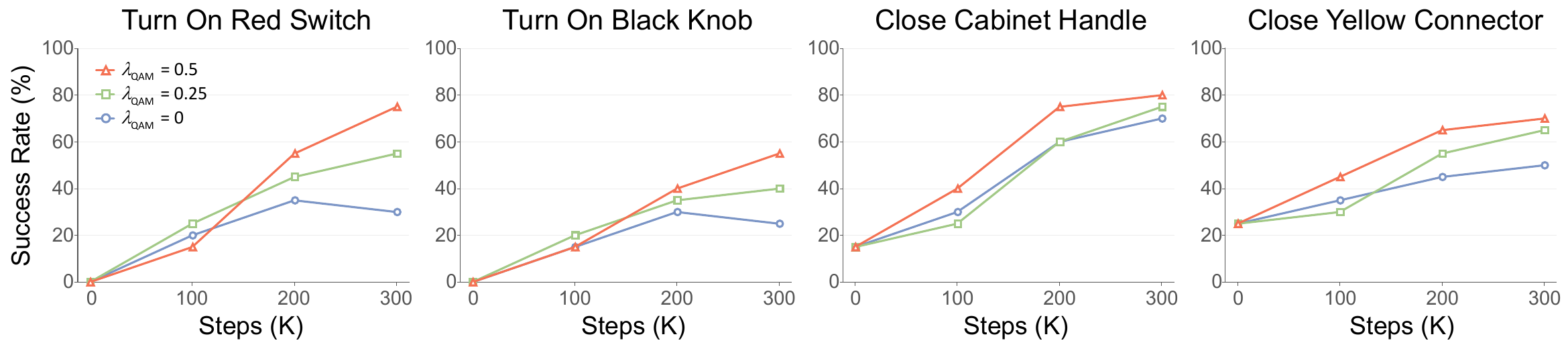}
\caption{Policy success rates under different QAM weights during offline training.}
\label{fig_7}
\end{figure*}

In contrast, when the frozen progress execution expert is applied to ordinary trajectories that were not used for its training, the predicted curves exhibit more pronounced non-monotonic variations, including local plateaus, progress regression, and subsequent recovery.

Ordinary trajectories provide useful supervision for offline policy optimization by rewarding progress and assigning lower or negative rewards to stagnation or regression. Thus, the same progress execution expert unifies online execution monitoring and offline policy optimization through progress-based reward relabeling.

\textit{2) Can Progress-Guided Offline Policy Improvement effectively leverage large-scale ordinary trajectories to further improve the success rate of a baseline VLA policy?} 

To evaluate the effectiveness of Progress-Guided Offline RL in improving a pretrained VLA policy, we compare policy performance on four representative power distribution operation tasks under different QAM weights, $\lambda_{\mathrm{QAM}}\in\{0,0.25,0.5\}$ (Fig. \ref{fig_7}). The results show that the policy success rate generally increases as offline optimization proceeds. Moreover, a larger $\lambda_{\mathrm{QAM}}$ yields more stable gains in the later stages of training, indicating that Q-learning with adjoint matching can effectively optimize the Flow-Matching policy by leveraging action-value information.

A key component of our approach is that the progress execution expert relabels reward-free ordinary trajectories with per-frame progress. The resulting progress increments serve as dense rewards in the TD targets of the Q networks. Compared with sparse-reward RL, the continuous progress reward can distinguish task advancement, stagnation, and regression, thereby providing finer-grained temporal credit assignment.

\begin{figure*}[htbp]
\centering
\includegraphics[width=0.90\textwidth]{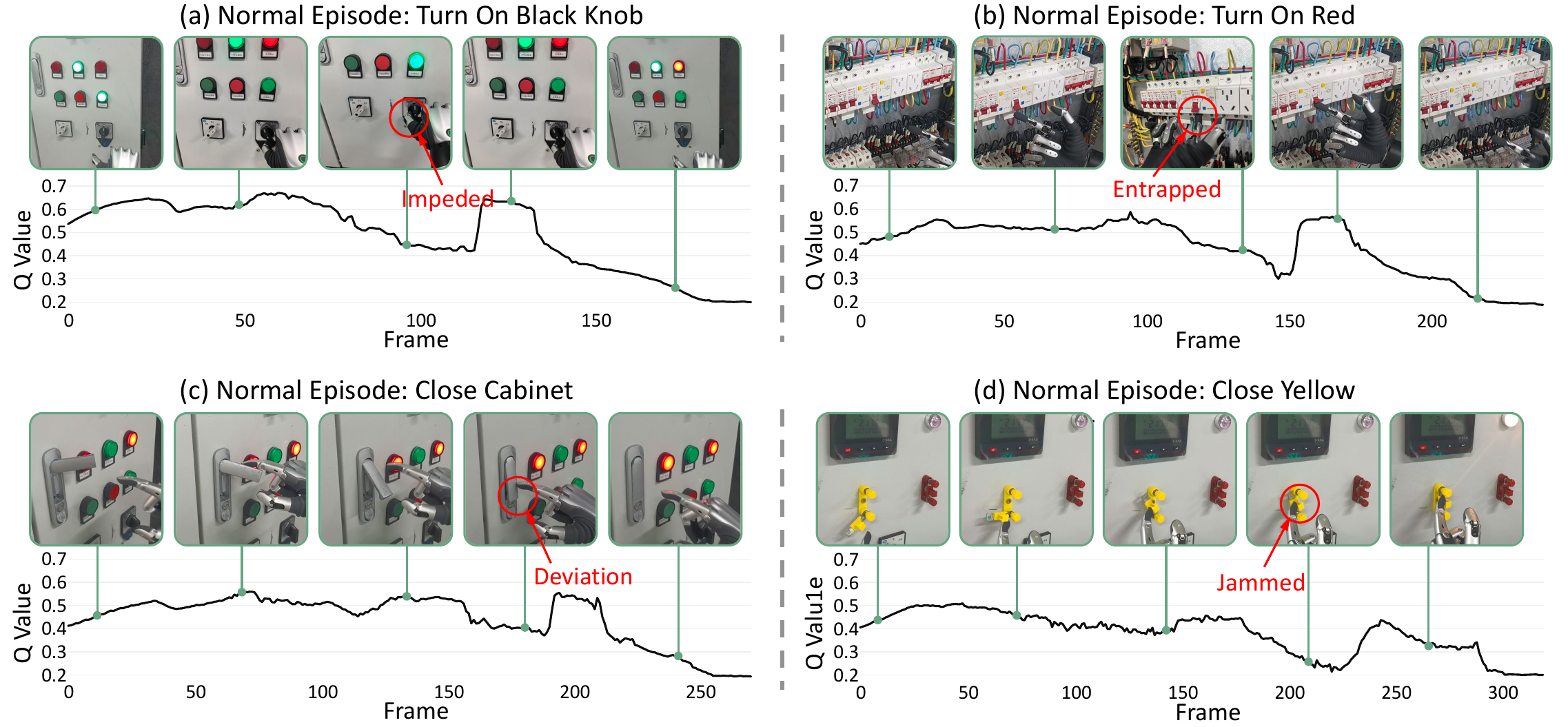}
\caption{Q-value estimates by the critic along ordinary trajectories for four representative tasks.}
\label{fig_8}
\end{figure*}

Fig. \ref{fig_8} shows the Q values estimated by the target critic along four ordinary trajectories. All four curves exhibit clear stage-wise variations. This indicates that the Critic does not simply learn a progress mapping that increases monotonically over time; instead, it assigns different values according to the current state and the advancement achieved by subsequent action chunks.

All four curves approach 0.2 near the end of the trajectories. This is because the terminal action chunk is no longer bootstrapped, and the remaining return mainly comes from the completion reward with a weight of 0.2. During training, the gradients of the target Critic with respect to the action chunks are normalized on a per-sample basis and then used to adjust the Flow-Matching velocity targets, providing stronger guidance toward action chunks that effectively advance the task in the ordinary trajectories. These results show that Progress-Guided Offline RL can transform ordinary trajectories without dense reward annotations into value signals that distinguish different stages of task execution, thereby providing a direction for policy improvement without online robot exploration.

\section{Conclusion}
This work proposes PowerVLA, a unified framework for dexterous manipulation and learning in power distribution operations. PowerVLA is designed to address two key challenges in real-world power operation tasks: reliable execution of long-horizon tasks and policy optimization in settings where online RL is impractical. Dexterous VLA enables coordinated action generation for contact-intensive tasks by decoupling the modeling of robotic arm and dexterous hand states. Execution-Aware Progress Monitoring explicitly identifies normal progression, completion, stagnation, and regression based on continuous task progress and completion status. Furthermore, PowerVLA unifies online execution monitoring and offline policy optimization through a shared progress execution expert. During online execution, the expert evaluates task progress and execution status. During offline optimization, it performs progress relabeling on the offline dataset to construct dense rewards, and further improves the base policy by combining value learning with Q-learning with adjoint matching.

Real-world experiments on two humanoid robot platforms demonstrate that PowerVLA achieves an average success rate of 90\% across fine-grained manipulation, long-horizon SOP, and tool-based inspection tasks, outperforming the strongest external baseline by 31 percentage points. Execution-aware progress monitoring enables reliable subtask transitions and timely error recovery, while progress-guided offline RL improves the overall success rate by 12 percentage points by exploiting previously underutilized trajectories. These results validate task progress as a unified signal for enhancing both execution reliability and policy performance without additional online RL interactions.

Future work will focus on improving the generalization of PowerVLA across diverse power distribution equipment and operating environments, incorporating force and tactile feedback to enhance progress estimation in contact-intensive tasks, and exploring continual offline policy improvement using accumulated deployment data. These efforts aim to further improve the reliability, adaptability, and safety of autonomous robotic operations in real-world power distribution systems.

\section*{Acknowledgments}
The authors would like to thank the Beijing Innovation Center of Humanoid Robotics for its contributions to robotic platform development, technical support, and teleoperation data collection for this work.


\bibliographystyle{IEEEtran}
\bibliography{ref.bib}

\vfill

\end{document}